\documentclass[letterpaper]{article} 
\usepackage{aaai2027}  

\usepackage[hyphens]{url}  
\usepackage{graphicx} 
\usepackage{natbib}  
\usepackage{caption} 
\usepackage{algorithm}
\usepackage{algorithmic}
\usepackage{amsmath, amssymb} 
\usepackage{newfloat}
\usepackage{listings}

\DeclareCaptionStyle{ruled}{labelfont=normalfont,labelsep=colon,strut=off} 
\floatstyle{ruled}
\newfloat{listing}{tb}{lst}{}
\floatname{listing}{Listing}

\usepackage{booktabs}
\title{TGSA: Topology-Guided Semantic Adaptation for Zero-Shot Node Classification on Text-Attributed Graphs with LLMs}
\author{
    Wenxuan Sun\textsuperscript{\rm 1}\equalcontrib,
    Yongqi Huang\textsuperscript{\rm 1}\equalcontrib,
    Jitao Zhao\textsuperscript{\rm 1},
    Dongxiao He\textsuperscript{\rm 1}\corresponding,
    Weixiong Zhang\textsuperscript{\rm 2}
}
\affiliations{
    \textsuperscript{\rm 1}School of Computer Science and Technology, Tianjin University, Tianjin, China\\
    \textsuperscript{\rm 2}Departments of Health Technology \& Informatics; Data Science \& Artificial Intelligence; and Computing, The Hong Kong Polytechnic University, Kowloon, Hong Kong\\
    \{sunwx, yqhuang, zjtao, hedongxiao\}@tju.edu.cn, weixiong.zhang@polyu.edu.hk
}

\begin{document}

\maketitle

\begin{abstract}
Text-Attributed Graphs (TAGs) incorporate rich text as attributes into graph structures, effectively modeling both node semantics and structural relationships. Traditional TAG learning methods typically require labels from a target graph, limiting their applicability to unseen graphs.  With powerful language understanding and zero-shot inference capabilities, Large Language Models (LLMs) offer promising solutions for learning on unseen TAGs without target labels. However, existing zero-shot TAG learning methods struggle to adequately characterize the label semantics of the target graph. First, they typically rely on manually designed label descriptions, which provide only coarse semantics and fail to capture diverse node characteristics within the same class. Second, these methods often overlook graph topologies, although interactions among nodes provide valuable contextual information for discovering label semantics. To address these issues, we propose a topology-guided method, called TGSA (Topology-Guided Semantic Adaptation), for discovering and adapting label semantics in target TAGs for zero-shot node classification. Specifically, we generate multiple prototypes through clustering within each pseudo-labeled class to capture diverse node characteristics and then refine them with topology-guided adaptation. The refined prototypes are further used to estimate task relevance among nodes and guide task-aware information propagation. Extensive experiments on 11 TAG benchmarks show that our new method consistently outperforms existing baselines.
\end{abstract}

\begin{links}
    \link{Code}{https://github.com/hedongxiao-tju/TGSA}
\end{links}

\section{Introduction}
Text-Attributed Graphs (TAGs) is an effective form of data to model relationships among entities, where nodes are combined with semantically rich textual attributes, and edges represent interactions between nodes. By integrating non-Euclidean topology with text attributes, TAGs provide a powerful representation for a wide range of real-world applications, including citation networks~\cite{Cora, bkd_academic}, social media platforms, and e-commerce systems~\cite{bkd_ecommerce_social}. 

Traditional TAG learning methods typically require labels from the target graph for training to be given, which limits their generalizability to unseen graphs. Meanwhile, obtaining high-quality annotations for large-scale networks is time-consuming and expensive and often requires domain expertise. Therefore, it is imperative to further advance TAG research, especially on label-scarce graphs and applications to zero-shot scenarios. Recent developments in Large Language Models (LLMs) have demonstrated remarkable performance improvement in a wide range of domains~\cite{gpt3.5, llm_cv}, highlighting their powerful language understanding and zero-shot generalizability. Inspired by the latest development, researchers have extended LLMs to graph learning~\cite{bkd_setting_few1, bkd_setting_few2}, aiming to generalize to unseen graphs and reduce reliance on labeled data. As a result, LLM-based TAG learning have emerged as a rapidly growing research direction, particularly in zero-shot settings~\cite{LLM_BP}.

Existing LLM-based TAG learning methods can be broadly categorized into two paradigms based on how they integrate graph structure and perform prediction: \textit{LLM-as-Predictor} and \textit{LLM-as-Enhancer}. \textit{LLM-as-Predictor} methods formulate TAG prediction tasks as text generation tasks, where graph structures are serialized into text~\cite{SNS} or mapped into token-level representations~\cite{LLaGA, GraphGPT, GraphCLIP, PromptGFM, GOFA}, and then fed into LLMs for generating label texts. Meanwhile, \textit{LLM-as-Enhancer} methods leverage LLMs to encode node texts~\cite{LLM_BP, ZeroG} or generate pseudo labels~\cite{DENSE, LLM-GNN, TAPE}, which are then used to facilitate downstream graph models.

However, existing zero-shot TAG learning methods fail to adequately characterize label semantics in target graphs. Specifically, this issue manifests in two aspects: (1) Coarse-grained label descriptions. Existing methods typically rely on manually designed label descriptions or simple label names to represent label information~\cite{ZeroG}, which provide only a coarse description of each class and fail to capture diverse characteristics of nodes in the same class. Textual attributes in TAGs are typically collected from real-world entities and contain rich information, while the characteristics relevant to labels may vary across nodes. Therefore, identifying label characteristics from such attributes is challenging. 
For example, in the History dataset, nodes under the class "Military" may reflect different characteristics of the same concept, such as wars, armies, weapons, and aviation, making it difficult to summarize the complex semantics with a single description. 
(2) Insufficient exploitation of neighborhood information. As textual attributes in TAGs contain diverse information, only part of which is related to class labels, identifying class characteristics from node attributes alone is challenging. Graph topologies provide valuable neighborhood information that can help identify label-relevant characteristics from node attributes. However, existing methods construct class prototypes from pseudo-labeled nodes mainly based on textual attributes~\cite{LLM_BP}, while overlooking the information provided by neighboring nodes.

To address these issues, we propose TGSA, a topology-guided method for discovering and adapting label semantics in target TAGs for zero-shot node classification. Specifically, given node representations and pseudo labels obtained from LLMs, we aim to construct class prototypes that capture label semantics from complex textual attributes and graph structures. To capture the diverse node semantic patterns within each class, we cluster nodes within each pseudo-labeled class and construct multiple semantic prototypes, where each prototype represents a specific semantic pattern. Unlike existing methods that construct label semantics solely from textual descriptions or node representations, we explicitly leverage graph topology to adapt these prototypes to target graphs. Specifically, we introduce learnable vectors for each prototype and optimize them with a topology-guided objective, enabling the prototypes to better characterize label semantics in target graphs. The adapted prototypes are then used to estimate semantic relevance between nodes and guide task-aware neighborhood aggregation. In summary, we make the following contributions:
\begin{itemize}
    \item We recognize that existing zero-shot TAG learning methods fail to effectively capture label semantics in target graphs due to coarse-grained label descriptions and insufficient exploitation of neighborhood information.
    
    \item We propose TGSA, a topology-guided semantic adaptation method that discovers label semantics from target TAGs. Specifically, TGSA constructs multiple semantic prototypes to capture diverse semantic patterns within each class, incorporates graph topologies to refine label semantics, and leverages the refined prototypes to guide task-aware propagation.
    
    \item Extensive experiments on 11 TAG benchmarks demonstrate that TGSA consistently outperforms existing baselines under zero-shot settings.
\end{itemize}

\section{Related Work}
Text-Attributed Graph (TAG) learning combines textual attributes with graph topology, requiring models to jointly capture semantic and structural information. Motivated by the strong language understanding and zero-shot generalization capabilities of recent LLMs, LLM-based methods have become a mainstream research direction in TAG learning. Existing methods mainly differ in how they leverage topology, and can be broadly categorized into two paradigms: \textit{LLM-as-Predictor} and \textit{LLM-as-Enhancer}. 
\subsection{LLM-as-Predictor}
LLM-as-Predictor methods aim to directly use LLMs for prediction by providing both node texts and graph structures as input, expecting LLMs to learn how to understand and utilize topology information~\cite{graph2text-or-graph2token}. Existing approaches either describe graph structures in natural language and feed it into LLMs together with node texts~\cite{LLMasEnhancerandLLMasPredictor, SNS}, or encode graph structures into representations and align them with the LLM input space \cite{LLaGA, GraphGPT, TEA-GLM}. While these methods benefit from the strong generalization ability of pretrained LLMs, they require either accurately describing complex graph structures in natural language or effectively aligning graph representations with LLM inputs, which remains challenging in zero-shot TAG learning. Some recent works further combine LLM and GNN predictions to exploit complementary strengths of both models~\cite{GNN-AS-JUDGE, Glance}.

\subsection{LLM-as-Enhancer}
Instead of requiring LLMs to directly perform prediction, LLM-as-Enhancer methods use the knowledge from pre-trained LLMs to provide additional information for graph learning. Existing approaches mainly exploit LLMs in two ways: generating supervision signals or enhancing node semantics. 
LLM-based pseudo-labeling methods leverage the pre-trained knowledge of LLMs to generate supervision signals for training graph models. Existing works further exploit graph topology during the labeling process, such as selecting specific nodes for LLM annotation or designing more effective query strategies~\cite{LLM-GNN, DENSE, Locle}. However, the knowledge encoded by LLMs may not always align with the semantics required by specific graph tasks.
For node representation enhancement, existing methods use LLMs to encode node texts and generate semantically rich representations, then incorporate graph topology to adjust these representations for downstream tasks~\cite{TAPE, LLM_BP, ZeroG}. Although these methods benefit from the rich semantic knowledge encoded by pre-trained LLMs, the obtained representations are still mainly based on general language knowledge and may not fully capture the semantics required by specific tasks. Moreover, some existing methods rely on manually designed prompts or pre-defined descriptions, making it difficult to automatically obtain task-relevant semantics from unlabeled TAGs.

\section{Notation and Problem Definition}
Given a text-attributed graph $\mathcal{G}=(\mathcal{V},\mathcal{E},\mathcal{T})$, where $\mathcal{V}=\{v_i\}_{i=1}^{n}$ denotes the node set, $\mathcal{E}$ denotes the edge set, and $\mathcal{T}=\{t_i\}_{i=1}^{n}$ represents the node-associated texts. We denote the adjacency matrix of $\mathcal{G}$ as $\mathbf{A}\in\mathbb{R}^{n\times n}$, where $\mathbf{A}_{ij}=1$ if $(v_i,v_j)\in\mathcal{E}$ and $\mathbf{A}_{ij}=0$ otherwise. We employ a pre-trained LLM encoder $f_{\theta}(\cdot)$ to encode texts into representations $\mathbf{x}_i=f_{\mathrm{LLM}}(t_i)\in\mathbb{R}^{d}$, and denote the node representation matrix as $\mathbf{X}\in\mathbb{R}^{n\times d}$.
\begin{figure*}[t]
\centering
\includegraphics[width=\textwidth]{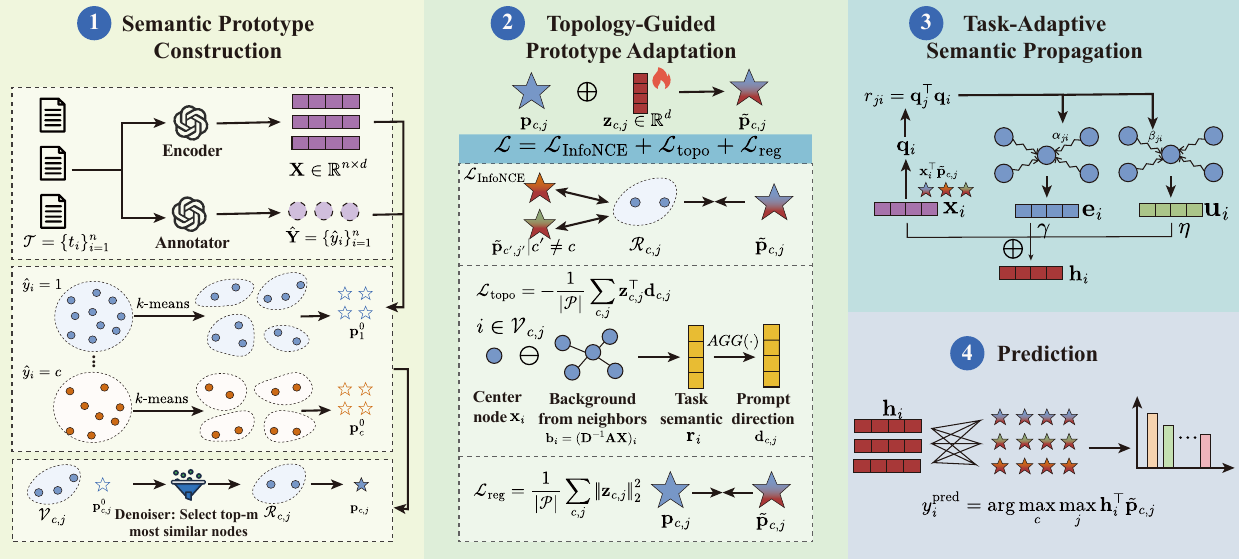} 
\caption{Overview of TGSA. Given node representations $\mathbf{X}$ and pseudo labels $\hat{\mathbf{Y}}$, we first apply class-wise $k$-means clustering to construct multi-prototypes ${\mathbf{p}_{c,j}}$. Then, we adapt prototypes with learnable prompts ${\mathbf{z}_{c,j}}$ guided by graph topology to obtain ${\tilde{\mathbf{p}}_{c,j}}$. Finally, we perform semantic-consistency-based propagation and prototype matching for node classification. }
\label{fig:model}
\end{figure*}
We focus on zero-shot node classification, where ground-truth labels of the target graph are unavailable during training. Given only the graph structure $\mathcal{E}$ and LLM-derived representations $\mathbf{X}$, the objective is to adapt both label semantics and node representations toward the downstream task without task-specific supervision. We use LLMs to generate pseudo labels $\hat{\mathbf{Y}}=\{\hat{y}_i\}_{i=1}^{n}$ for nodes, where $\hat{y}_i\in\{1,\ldots,C\}$ denotes the pseudo label of node $v_i$.  These assignments serve as initial semantic priors for subsequent prototype construction.

\section{Method}
The overall framework of the proposed method is illustrated in Figure \ref{fig:model}. Specifically, given the node representations $\mathbf{X}$ and pseudo labels $\hat{\mathbf{Y}}$ generated by LLMs, we first perform Semantic Prototype Construction, where we cluster node representations within each class based on $\hat{\mathbf{Y}}$ to obtain $k_c$ semantic prototypes for each class $c$. The $j$-th prototype of class $c$ is denoted as $\mathbf{p}_{c,j}$, which provides initial fine-grained semantics. Building upon the prototypes, we perform Topology-Guided Prototype Adaptation, where we introduce a learnable prompt vector $\mathbf{z}_{c,j}$ for each prototype and leverage graph topology to refine $\mathbf{p}_{c,j}$ into the adapted prototype $\tilde{\mathbf{p}}_{c,j}$. Through this process, we obtain fine-grained label semantics for downstream tasks. We then perform Task-Adaptive Semantic Propagation, where we exploit the refined prototypes to estimate semantic consistency among neighboring nodes and selectively aggregate task-relevant neighborhood information to obtain refined node representations.

\subsection{Semantic Prototype Construction }
Based on the LLM-derived node representations $\mathbf{X}$ and pseudo-labels $\hat{\mathbf{Y}}$, we construct multiple semantic prototypes to model the latent semantic structures within each class. Although $\hat{\mathbf{Y}}$ provides a coarse semantic partition, nodes within the same class may still exhibit diverse characteristics due to the complexity of textual attributes. Therefore, we construct multiple prototypes through clustering, where each prototype captures a different semantic pattern within the class.

Specifically, we denote the nodes assigned to pseudo-labeled class $c$ as $\mathcal{V}_c=\{i\mid \hat{y}_i=c\}$. We perform spherical $k$-means clustering over normalized representations within each class as follows:
\begin{equation}
\{\mathcal{V}_{c,j}\}_{j=1}^{k_c}
=
\mathop{k\text{-}\mathrm{means}}
\left(
\{\mathbf{x}_i\mid i\in\mathcal{V}_c\},k_c
\right),
\end{equation}
where $\mathcal{V}_{c,j}$ represents the $j$-th cluster in class $c$. $k_c=\min(k,|\mathcal{V}_c|)$ denotes the number of clusters for class $c$, and $k$ is a hyperparameter controlling the number of clusters.

For each cluster $\mathcal{V}_{c,j}$, we compute an initial prototype by aggregating the corresponding node representations:
\begin{equation}
\mathbf{p}^{0}_{c,j}
=
\operatorname{norm}
\left(
\frac{1}{|\mathcal{V}_{c,j}|}
\sum_{i\in\mathcal{V}_{c,j}}\mathbf{x}_i
\right),
\end{equation}
where $\operatorname{norm}(\cdot)$ denotes $L_2$ normalization. Since the pseudo-labels generated by the LLM may contain incorrect labels, directly aggregating all nodes within a cluster may introduce noise into the prototype. To obtain more representative prototypes, we select the top-$m$ most representative nodes $\mathcal{R}_{c,j}$ with the highest cosine similarities to the initial prototype:
\begin{equation}
\mathcal{R}_{c,j}
=
\operatorname{Top}_{m}
\left(
\{i\in\mathcal{V}_{c,j}\},
\mathbf{x}_i^\top\mathbf{p}^{0}_{c,j}
\right).
\end{equation}
The final prototype is then obtained from the selected representative nodes as:
\begin{equation}
\mathbf{p}_{c,j}
=
\operatorname{norm}
\left(
\frac{1}{|\mathcal{R}_{c,j}|}
\sum_{i\in\mathcal{R}_{c,j}}\mathbf{x}_i
\right).
\end{equation}
Accordingly, each class $c$ is represented by a prototype set $\mathcal{P}_c=\{\mathbf{p}_{c,j}\}_{j=1}^{k_c}$, which is further adapted in the subsequent topology-guided prototype adaptation.

\subsection{Topology-Guided Prototype Adaptation}
Although the constructed prototypes capture diverse characteristics within each class, they are derived from node attributes that may contain information unrelated to the labels. To further identify label-related characteristics, we incorporate graph topology as additional guidance for prototype adaptation. Specifically, we introduce a learnable semantic prompt vector $\mathbf{z}_{c,j}\in\mathbb{R}^{d}$ for each prototype $\mathbf{p}_{c,j}$ and obtain the adapted prototype as: 
\begin{equation}
\tilde{\mathbf{p}}_{c,j}
=
\operatorname{norm}
(\mathbf{p}_{c,j}+\mathbf{z}_{c,j}).
\end{equation}
As node representations contain both the information shared with their neighborhood and the characteristics that distinguish the node from its surrounding context, we use neighborhood aggregation to capture the shared contextual information and the residual between the node representation and its neighborhood representation to extract node-specific characteristics. Specifically, for a node $v_i$, we obtain its neighborhood background as $\mathbf{b}_i=(\mathbf{D}^{-1}\mathbf{A}\mathbf{X})_i$, where $\mathbf{D}$ is the degree matrix of $\mathbf{A}$,
and define the residual representation as $\mathbf{r}_i=\mathbf{x}_i-\mathbf{b}_i$. We aggregate the residual representations of nodes within the same cluster $\mathcal{V}_{c,j}$ as $\mathbf{d}_{c,j}$ to guide the optimization direction for adapting the prompt vector $\mathbf{z}_{c,j}$:
\begin{equation}
\mathbf{d}_{c,j}
=
\operatorname{norm}
\left(
\frac{1}{|\mathcal{V}_{c,j}|}
\sum_{i\in\mathcal{V}_{c,j}}
\mathbf{r}_i
\right),
\end{equation}
where $\operatorname{norm}(\cdot)$ denotes $L_2$ normalization, which maps the aggregated residual representation into a unit vector for prototype adaptation. Accordingly, we constrain the update direction of each prompt vector $\mathbf{z}_{c,j}$ to align with $\mathbf{d}_{c,j}$ through:
\begin{equation}
\mathcal{L}_{\mathrm{topo}}
=
-
\frac{1}{|\mathcal{P}|}
\sum_{c,j}
\mathbf{z}_{c,j}^{\top}\mathbf{d}_{c,j},
\end{equation}
where $\mathcal{P}$ denotes the set of all prototypes. To preserve the original semantic knowledge encoded by LLMs, we further constrain the magnitude of class prompts with:
\begin{equation}
\mathcal{L}_{\mathrm{reg}}
=
\frac{1}{|\mathcal{P}|}
\sum_{c,j}
\left\|
\mathbf{z}_{c,j}
\right\|_2^2.
\end{equation}

To further enhance the discrimination between different classes, we introduce a prototype-level contrastive loss. Let $\tilde{\mathbf{p}}_{c,j}$ denote the $j$-th adapted prototype of class $c$. For each representative node $i\in\mathcal{R}_{c,j}$, $\tilde{\mathbf{p}}_{c,j}$ is treated as the positive prototype, while $\tilde{\mathbf{p}}_{c',j'}$ with $c'\neq c$  are treated as negative prototypes. The contrastive objective is formulated as:
\begin{equation}
\begin{aligned}
&-\mathcal{L}_{\mathrm{InfoNCE}}
=
\\
&\sum\limits_{c,j}
\sum\limits_{i\in\mathcal{R}_{c,j}}
\log
\frac{
\exp(\mathbf{x}_{i}^{\top}\tilde{\mathbf{p}}_{c,j}/\tau)
}{
\exp(\mathbf{x}_{i}^{\top}\tilde{\mathbf{p}}_{c,j}/\tau)
+
\sum\limits_{c'\neq c}
\sum\limits_{j'=1}^{K_{c'}}
\exp(\mathbf{x}_{i}^{\top}\tilde{\mathbf{p}}_{c',j'}/\tau)
}.
\end{aligned}
\end{equation}
where $\mathcal{R}_{c,j}$ denotes the representative nodes selected from  cluster $\mathcal{V}_{c,j}$. The contrastive loss is averaged over all representative nodes during optimization. Prototypes within the same class are not treated as negative samples since they capture different semantic patterns of the same class.

The overall optimization objective is defined as:
\begin{equation}
\mathcal{L}
=
\mathcal{L}_{\mathrm{InfoNCE}}
+
\mathcal{L}_{\mathrm{topo}}
+
\mathcal{L}_{\mathrm{reg}}.
\end{equation}

\subsection{Task-Adaptive Semantic Propagation}
Although the adapted prototypes provide expressive information for label semantics, node representations are still encoded from textual attributes. To incorporate structural information, we estimate the semantic consistency between connected nodes based on the refined prototypes $\tilde{\mathbf{p}}_{c,j}$. According to the consistency scores, we assign larger weights to semantically consistent neighbors for representation enhancement and use inconsistent neighbors to reduce the influence of inconsistent contexts. Specifically, for each node $v_i$, we calculate the similarity between the node representation and multiple refined prototypes as follows:
\begin{equation}
s_i(c)=\max_j \mathbf{x}_i^\top\tilde{\mathbf{p}}_{c,j}.
\end{equation}
The scores are normalized via softmax to obtain the semantic distribution to refined prototypes of node $v_i$ as $\mathbf{q}_i=\operatorname{softmax}(\mathbf{s}_i/\tau_p)$, where $\tau_p$ is the temperature parameter. For an edge $(v_j,v_i)\in\mathcal{E}$, we measure the distribution consistency between nodes $v_j$ and $v_i$ as:
\begin{equation}
r_{ji}=\mathbf{q}_j^\top\mathbf{q}_i,
\end{equation}
\begin{table*}[t]
\centering
\small
\begin{tabular}{l|ccccccc|cccc}
\toprule
\textbf{Method}
& \textbf{Cora}
& \textbf{Citeseer}
& \textbf{Pubmed}
& \textbf{History}
& \textbf{Children}
& \textbf{Sports.}
& \textbf{Wiki.}
& \textbf{Cornell}
& \textbf{Texas}
& \textbf{Wiscon.}
& \textbf{Wash.}
\\
\midrule

\multicolumn{12}{c}{\textit{Vanilla Text Encoders}}\\
\midrule

SBERT
& 69.75 & 66.69 & 70.57 & 53.53 & 22.59 & 43.79 & 59.06
& 63.66 & 64.58 & 62.10 & 63.52
\\

RoBERTa
& 70.71 & 66.95 & 69.54 & 55.39 & 24.25 & 41.51 & 59.08
& 61.68 & 62.25 & 60.33 & 60.60
\\

Text-E-3-L
& 71.90 & 66.24 & 75.96 & 50.15 & 24.68 & 58.39 & 61.78
& 81.50 & 75.42 & 73.14 & 66.35
\\

LLM2Vec
& 67.34 & 67.13 & 74.57 & 53.14 & 25.56 & 57.00 & 62.34
& 81.26 & 76.68 & 73.36 & 65.92
\\

\midrule

\multicolumn{12}{c}{\textit{Vanilla LLMs}}\\
\midrule

GPT-3.5-turbo
& 70.11 & 66.83 & 89.75 & 55.07 & 29.73 & \underline{67.21} & 65.53
& 45.54 & 56.14 & 58.86 & 51.09
\\

GPT-4o
& 70.29 & 64.77 & \underline{89.85} & 53.30 & \underline{30.76} & 66.35 & 66.10
& 45.54 & 63.10 & 56.60 & 48.90
\\

\midrule

\multicolumn{12}{c}{\textit{LLM-based Graph Models}}\\
\midrule

OFA
& 20.36 & 41.31 & 28.18 & 8.25 & 3.05 & 15.18 & 30.77
& 29.84 & 11.77 & 4.80 & 6.04
\\

GOFA
& 71.06 & 65.72 & 74.76 & 56.25 & 12.15 & 37.87 & \underline{68.62}
& 39.50 & 38.37 & 32.51 & 31.02
\\

GraphGPT
& 17.48 & 13.93 & 42.94 & 12.31 & 9.94 & 4.53 & 33.59
& 10.18 & 18.48 & 12.35 & 20.64
\\

LLaGA
& 11.62 & 19.52 & 7.56 & 7.95 & 10.09 & 1.84 & 10.98
& 12.57 & 15.51 & 15.09 & 10.48
\\

UniGLM
& 45.57 & 52.26 & 70.33 & 44.24 & 21.48 & 33.46 & 55.05
& 23.03 & 21.39 & 27.16 & 24.01
\\

ZeroG
& 60.40 & 50.35 & 74.68 & 36.55 & 12.72 & 14.27 & 46.74
& 10.47 & 53.48 & 12.66 & 8.30
\\

LLM-BP
& \underline{72.59} & \underline{69.51} & 75.55 & \underline{59.86} & 24.81 & 61.92 & 67.75
& 83.28 & \underline{81.66} & \underline{77.75} & \underline{73.14}
\\

LLM-BP (Appr.)
& 71.41 & 68.66 & 76.81 & 59.49 & 29.40 & 61.51 & 67.96
& \underline{84.92} & 79.39 & 75.65 & 70.04
\\

\midrule

\textbf{Ours}
& \textbf{76.32} & \textbf{70.80} & \textbf{90.02}
& \textbf{68.99} & \textbf{35.41} & \textbf{73.53}
& \textbf{73.86}
& \textbf{88.48} & \textbf{90.91}
& \textbf{89.06} & \textbf{79.48}
\\

\bottomrule
\end{tabular}

\caption{
Accuracy (\%) comparison on zero-shot node classification. Dataset names are abbreviated due to space limitations. Best results are in bold and runner-up results are underlined.}
\label{tab:main_results}
\end{table*}
which indicate how similar the nodes are in prototype space. Based on the consistency scores, we construct two aggregation weights to distinguish different types of neighborhood information. Specifically, $\alpha_{ji}$ assigns larger weights to neighbors with higher semantic consistency to aggregate task-relevant information, while $\beta_{ji}$ assigns larger weights to neighbors with lower semantic consistency to characterize the information from semantically inconsistent neighbors. We calculate $\alpha$ and $\beta$ as follows:
{\small
\begin{equation}
\alpha_{ji}
=
\frac{\exp(r_{ji}/\tau_e)}
{\sum\limits_{l\in\mathcal{N}(i)}\exp(r_{li}/\tau_e)},
\;
\beta_{ji}
=
\frac{\exp((1-r_{ji})/\tau_e)}
{\sum\limits_{l\in\mathcal{N}(i)}\exp((1-r_{li})/\tau_e)}.
\end{equation}
}
The semantically consistent and inconsistent neighborhood information are aggregated as follows:
\begin{equation}
\mathbf{e}_i
=
\sum_{j\in\mathcal{N}(i)}
\alpha_{ji}\mathbf{x}_j,
\;
\mathbf{b}_i
=
\sum_{j\in\mathcal{N}(i)}
\beta_{ji}\mathbf{x}_j.
\end{equation}
Then the residual representation is obtained as $\mathbf{u}_i=\mathbf{x}_i-\mathbf{b}_i$, which reduces the interference from semantically inconsistent neighbors. Finally, we combine the original representation with the two topology-aware signals to obtain the refined node representation:
\begin{equation}
\mathbf{h}_i
=
\operatorname{norm}
(
\mathbf{x}_i+\gamma\mathbf{e}_i+\eta\mathbf{u}_i
),
\end{equation}
where $\gamma$ and $\eta$ control the contributions of the two adaptive signals. The final prediction is performed by matching the refined node representation with the prototypes:
\begin{equation}
y_i^{\mathrm{pred}}
=
\arg\max_c\max_j
\mathbf{h}_i^\top\tilde{\mathbf{p}}_{c,j},
\end{equation}
where the node is assigned to the class of its closest prototype.
\section{Experiment}
\subsection{Experimental Setup}
\subsubsection{Datasets.}
We evaluate our method on 7 homophilic and 4 heterophilic datasets, covering citation networks including Cora~\cite{Cora}, CiteSeer~\cite{Citeseer} and PubMed~\cite{PubMed}, e-commerce networks including History, Children and Sportsfit~\cite{Amazon}, knowledge graph WikiCS~\cite{WikiCS}, and webpage networks including Cornell, Texas, Wisconsin, Washington~\cite{WebKB}.

\subsubsection{Baselines.}
We compare the proposed method against three types of representative baselines: 
\begin{itemize}
    \item  Vanilla text encoders, including SBERT~\cite{Sbert}, RoBERTa~\cite{RoberTa}, OpenAI’s Text-Embedding-3-Large (Text-E-3-L)~\cite{text-embedding3-large} and LLM2Vec~\cite{LLM2Vec}.
    \item Vanilla LLMs, including GPT-3.5-turbo~\cite{gpt3.5} and GPT-4o~\cite{gpt4o}. 
    \item LLM-based Graph Models, including GraphGPT~\cite{GraphGPT}, LLaGA~\cite{LLaGA}, GOFA~\cite{GOFA}, UniGLM~\cite{UniGLM}, ZeroG~\cite{ZeroG}, OFA~\cite{OFA}, and LLM-BP~\cite{LLM_BP}. 
\end{itemize}

\subsubsection{Detailed Settings.}Following LLM-BP, we adopt the datasets, data splits, GPT-4o-generated pseudo labels, and node representations released by LLM-BP for fair comparison. We use node representations encoded by Text-E-3-L by default, as it has a comparable model size and achieves similar performance to the encoder used in LLM-BP. All experiments are repeated with 30 random seeds, and the class prompts are optimized for 200 epochs. We tune the key hyperparameters of our method on each dataset individually, including the number of prototypes per class $k \in \{1, 2, 3, 5, 10, 20, 50\}$, the number of selected pseudo-labeled nodes per class $m \in \{10, 20, 50, 100\}$, and the propagation weights $\gamma, \eta \in \{0, 0.25, 0.5, 0.75, 1\}$. All experiments are conducted on a single NVIDIA RTX 5090 GPU with 32 GB of memory. Additional hyperparameter and implementation details are provided in Appendix.

\begin{table*}[t]
\centering
\small
\setlength{\tabcolsep}{1.3mm}
\begin{tabular}{l|ccc|lllllllllll}
\toprule
\textbf{Variant}
& \textbf{MP}
& \textbf{PA}
& \textbf{TP}
& \textbf{Cora}
& \textbf{Citeseer}
& \textbf{Pubmed}
& \textbf{History}
& \textbf{Children}
& \textbf{Sports.}
& \textbf{Wiki.}
& \textbf{Cornell}
& \textbf{Texas}
& \textbf{Wiscon.}
& \textbf{Wash.}
\\
\midrule

Base
& & &
& 74.54 & 64.73 & 76.22 & 50.04 & 24.16 & 67.62 & 67.32
& 84.29 & 86.63 & 82.64 & 71.18
\\

w/ MP
& \checkmark & &
& 74.30 & 69.12 & 88.55 & 60.87 & 32.68 & 68.17 & 71.08
& 84.29 & 86.63 & 82.64 & 71.18
\\

w/ PA
& & \checkmark &
& 74.35 & 66.21 & 76.24 & 56.50 & 27.17 & 70.20 & 68.92
& 88.48 & 90.91 & 86.79 & 72.05
\\

w/ TP
& & & \checkmark
& 74.54 & 66.21 & 76.39 & 51.99 & 24.87 & 70.29 & 69.73
& 86.39 & \textbf{91.98} & 85.28 & 79.48
\\

w/ MP+PA
& \checkmark & \checkmark &
& 75.36 & 69.89 & 90.02 & 68.44 & 34.56 & 71.60 & 72.20
& 88.48 & 90.91 & 86.79 & 72.05
\\

w/ MP+TP
& \checkmark & & \checkmark
& 75.20 & 69.81 & 88.55 & 60.46 & 32.92 & 69.38 & 72.76
& 86.39 & 91.98 & 85.28 & 79.48
\\

w/ PA+TP
& & \checkmark & \checkmark
& 75.09 & 67.19 & 78.35 & 57.55 & 27.84 & 72.84 & 71.15
& 88.48 & 90.91 & 89.06 & 79.48
\\

\midrule

\textbf{Full}
& \checkmark & \checkmark & \checkmark
& \textbf{76.32} & \textbf{70.80} & \textbf{90.02}
& \textbf{68.99} & \textbf{35.41}
& \textbf{73.53} & \textbf{73.86}
& \textbf{88.48} & 90.91
& \textbf{89.06} & \textbf{79.48}
\\

\bottomrule
\end{tabular}

\caption{Component analysis of the proposed framework. MP, PA, and TP denote multi-prototype construction, class prompt adaptation, and topology-guided propagation, respectively. Best results are in bold.}
\label{tab:ablation}
\end{table*}

\begin{table*}[t]
\centering
\small
\begin{tabular}{l|ccccccccccc}
\toprule
\textbf{Embedding}
& \textbf{Cora}
& \textbf{Citeseer}
& \textbf{Pubmed}
& \textbf{History}
& \textbf{Children}
& \textbf{Sports.}
& \textbf{Wiki.}
& \textbf{Cornell}
& \textbf{Texas}
& \textbf{Wiscon.}
& \textbf{Wash.}
\\
\midrule

SBERT
& 74.52 & 70.59 & 88.00 & 68.02 & 33.71 & 69.83 & 72.62
& 73.82 & 83.42 & 58.49 & 68.56
\\

RoBERTa
& 75.34 & 70.72 & 87.32 & 68.64 & 34.52 & 69.77 & 72.96
& 67.02 & 83.96 & 66.79 & 69.87
\\

LLM2Vec
& 72.42 & 70.22 & 85.08 & 67.46 & \textbf{35.60}& \textbf{74.10} & 73.75
& 86.39 & 89.84 & 78.13 & 78.36
\\

\midrule

Text-E-3-L
& \textbf{76.32} & \textbf{70.80} & \textbf{90.02}
& \textbf{68.99} & 35.41 & 73.53 & \textbf{73.86}
& \textbf{88.48} & \textbf{90.91}
& \textbf{89.06} & \textbf{79.48}\\

\bottomrule
\end{tabular}

\caption{Robustness analysis with different text embedding models. Best results are in bold.}
\label{tab:embedding_robustness}
\end{table*}

\subsection{Performance Analysis}
We compare our method against text encoders, vanilla LLMs, and LLM-based TAG learning methods on 11 public TAG benchmarks. As shown in Table \ref{tab:main_results}, text encoders and vanilla LLMs achieve competitive performance on several datasets, demonstrating the strong capability of pre-trained language models in understanding textual information. However, these methods do not exploit graph topology, which limits their performance on TAG node classification. LLM-based TAG learning methods further incorporate graph structures. GraphGPT, LLaGA, GOFA, ZeroG, and OFA obtain label information through textual descriptions. Such descriptions are coarse-grained and cannot fully capture the diverse characteristics of nodes within the same class, resulting in limited generalization to unseen TAGs. UniGLM trains an MLP for classification but does not explicitly adapt label information to the target graph. LLM-BP and encoder-based methods construct class prototypes by aggregating node representations, while these prototypes are constructed from textual attributes without considering neighborhood information, making it difficult to distinguish label-related characteristics from other information contained in node attributes. In contrast, our method discovers and adapts label information from the target TAG by jointly exploiting node attributes and graph topology. By constructing multiple prototypes and refining them with topology information, our method better captures diverse characteristics within each class and achieves superior performance across most benchmarks.
\begin{figure}[t]
\centering
\includegraphics[width=\linewidth]{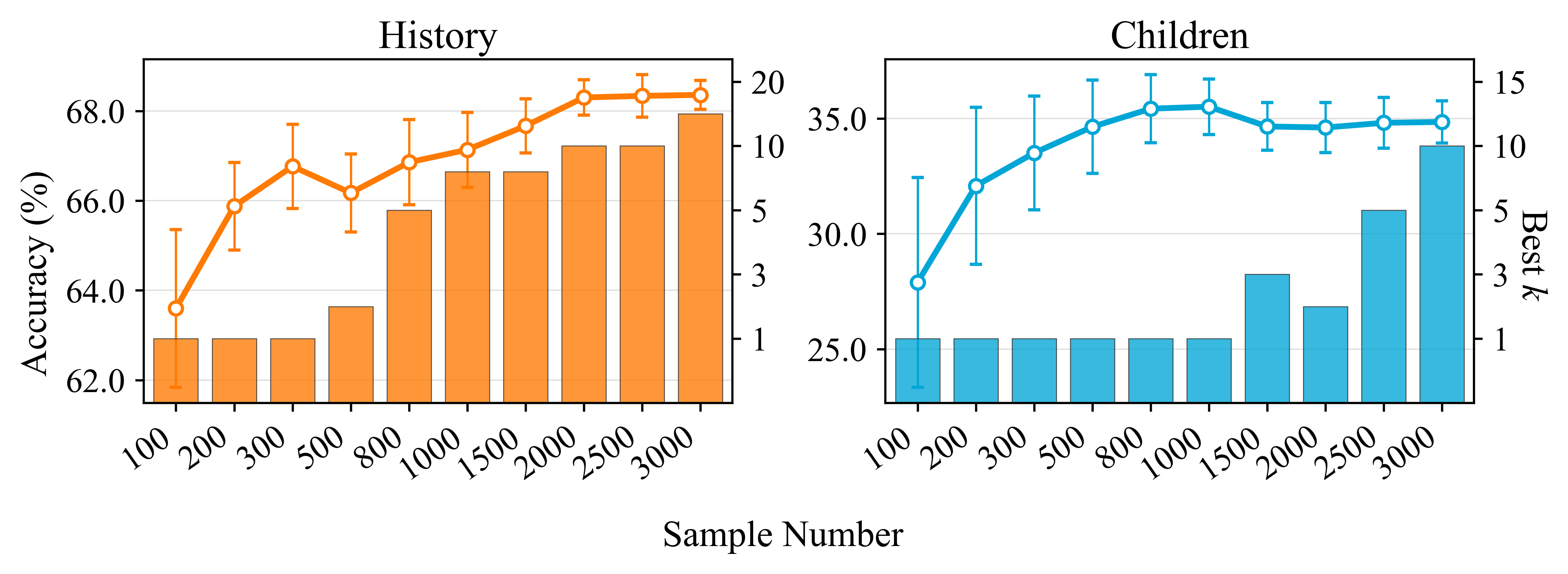} 
\caption{Accuracy and best $k$ across pseudo label numbers.}
\label{fig:sample_num}
\end{figure}
\begin{figure*}[t]
\centering
\includegraphics[width=\textwidth]{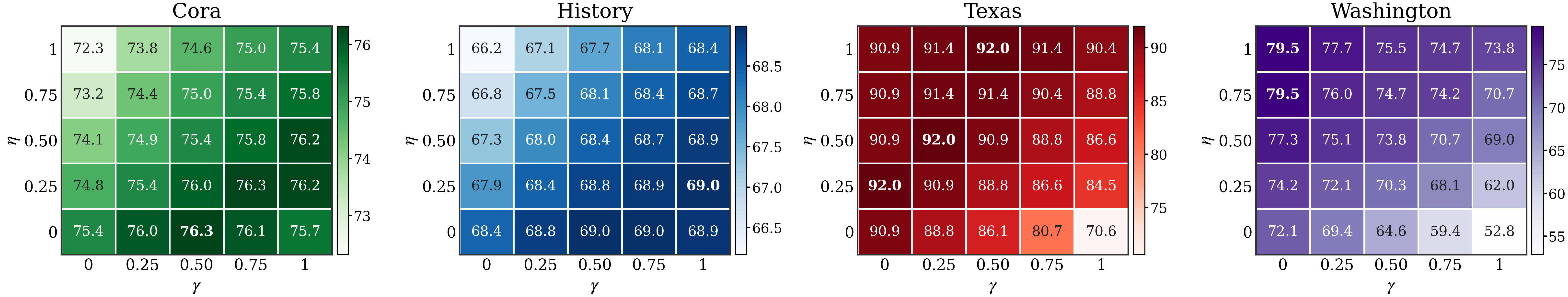} 
\caption{Hyperparameter analysis of $\gamma$ and $\eta$.}
\label{fig:hyper_propagation}
\end{figure*}
\subsection{Ablation Study}
We conduct ablation studies by progressively adding Semantic Prototype Construction (MP), Topology-Guided Prototype Adaptation (PA), and Task-Adaptive Propagation (TP). The Base model averages pseudo-labeled node representations to construct one prototype per class. As shown in Table \ref{tab:ablation}, the complete model achieves the best performance on most datasets. MP generally improves the Base model, confirming the benefit of modeling intra-class diversity. Further incorporating PA and TP provides additional gains on most datasets, indicating that topology-guided prototype refinement and task-adaptive propagation further adapts the prototypes and node representations. For WebKB datasets, we use one prototype per class, making MP equivalent to Base, because $k$-means may overfit the limited number of nodes, as analyzed in Fig. \ref{fig:sample_num}.

\subsection{Hyperparameter Analysis}
We investigate the impact of two propagation coefficients, $\gamma$ and $\eta$, which control the contributions of $\mathbf{e}_i$ and $\mathbf{u}_i$, respectively. As shown in Fig. \ref{fig:hyper_propagation}, the optimal configurations vary across datasets due to their different topology properties. For homophilic datasets, larger $\gamma$ generally achieves better performance, indicating that aggregating topology-consistent information effectively improves node representations. In contrast, heterophilic datasets prefer larger $\eta$, demonstrating the importance of topology residual when neighboring nodes provide complementary semantics. These results verify that the proposed propagation mechanism can effectively utilize different graph signals under diverse topology patterns.

\begin{figure}[t]
\centering
\includegraphics[width=\linewidth]{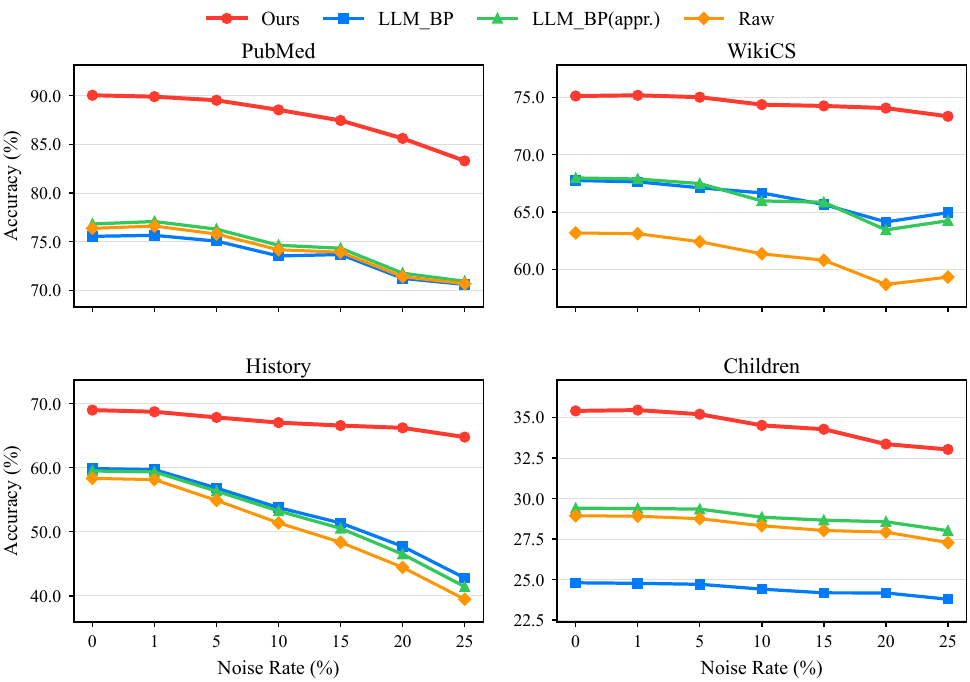} 
\caption{Robustness of different noise ratios. Raw denotes the results obtained by directly constructing class prototypes from original text embeddings.}
\label{fig:noisy}
\end{figure}

\begin{figure}[t]
\centering
\includegraphics[width=\linewidth]{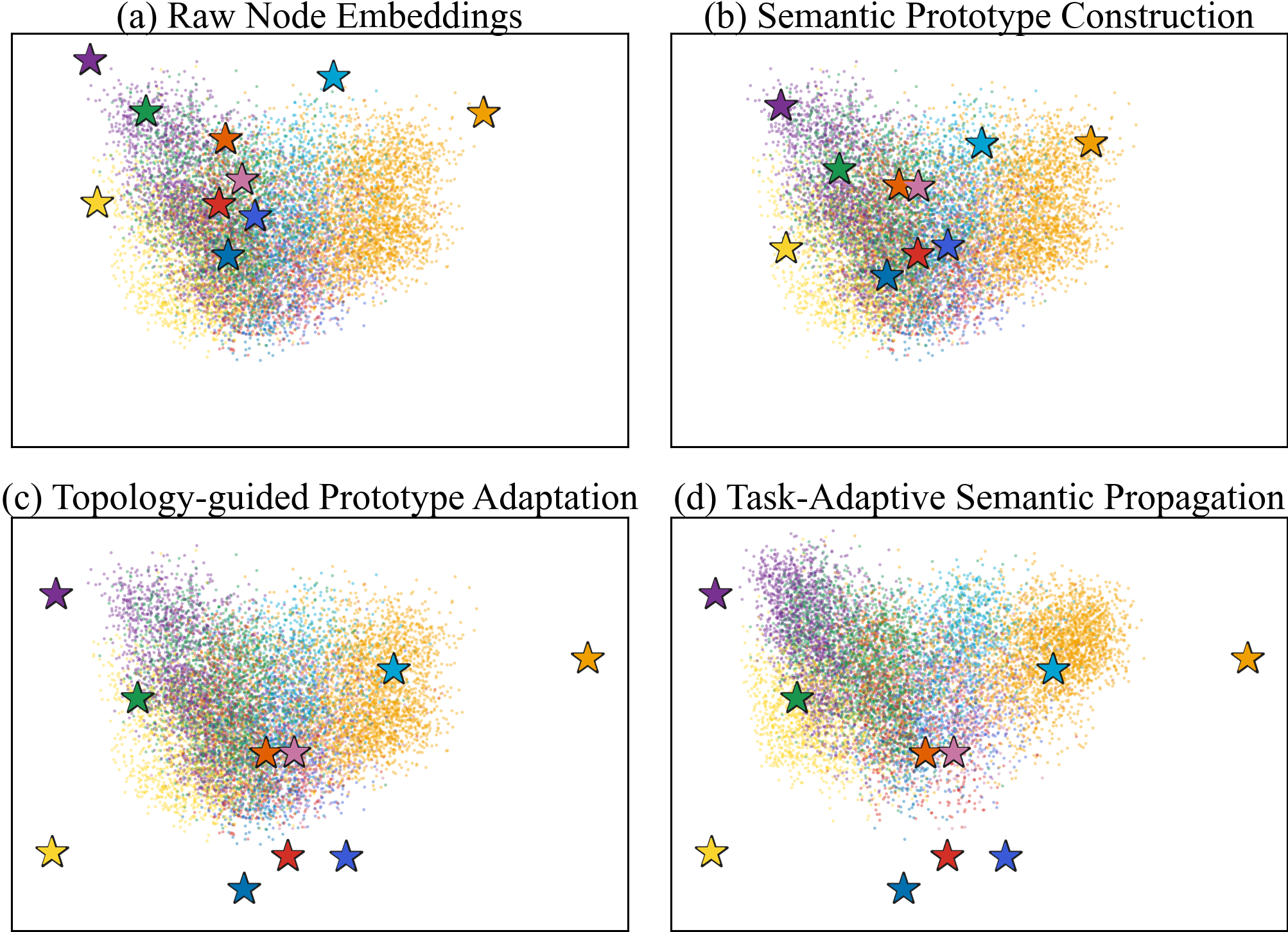} 
\caption{Visualization of WikiCS.}
\label{fig:visualization}
\end{figure}

\subsection{Effect of Sample Size}
To investigate the impact of pseudo-labeled nodes on prototype construction, we randomly sample different numbers of pseudo-labeled nodes to construct class prototypes. As shown in Fig. \ref{fig:sample_num}, the optimal number of prototypes generally increases with more sampled nodes, indicating that sufficient pseudo-labeled nodes provide richer class information and enable the model to capture more diverse characteristics within each class. However, the performance does not continuously improve as the number of sampled nodes increases. This suggests that performance is jointly affected by the quantity and quality of pseudo labels, as more nodes provide richer class information, but they may also introduce additional noise.

\subsection{Robustness to Different Text Embedding Models}
We evaluate our method with different text embedding models, including SBERT, RoBERTa, LLM2Vec, and Text-E-3-L. As shown in Table \ref{tab:embedding_robustness}, our method remains effective across different embedding models, suggesting that its effectiveness does not rely on a particular text encoder. These results indicate that the proposed method can refine text representations produced by diverse encoders using topology information and adapt them to zero-shot TAG node classification.

\subsection{Robustness to Pseudo-label Noise}
We evaluate the robustness of our method against noisy pseudo labels by randomly flipping a proportion of pseudo labels to other classes. As shown in Fig. \ref{fig:noisy}, our method consistently achieves better performance than baselines under different noise ratios. Although the quality of pseudo labels decreases with increasing noise levels, our method remains relatively robust. This is because our method selects reliable pseudo-labeled nodes through top-$m$ filtering when constructing prototypes, reducing the impact of noisy pseudo labels and maintaining more reliable class representations.

\subsection{Visualization}
To analyze the effect of each component, we visualize the representation space at different stages on WikiCS. For better visualization, we average the multiple prototypes within each class to obtain a central prototype. As shown in Fig. \ref{fig:visualization}, multi-prototype construction captures more diverse class characteristics, topology-guided prototype adaptation further refines the prototype positions, and task-aware semantic propagation improves intra-class compactness and inter-class separability of node representations.

\section{Conclusion}
In this paper, we identify an important challenge in zero-shot TAG learning of obtaining sufficient label information from the target graph. Due to complex textual attributes, nodes in the same class can show diverse characteristics, so label descriptions alone fail to capture sufficient class semantics. Meanwhile, graph topology supplies neighborhood information for identifying and refining task-related characteristics. To address this challenge, we propose a method leveraging both textual attributes and graph structures to adapt label semantics, via multi-prototype construction, topology-guided adaptation, and propagation of task-relevant information. Extensive experiments across 11 TAG benchmarks show its superiority over prior methods, verifying the value of fine-grained label semantics and topological guidance.

\section*{Acknowledgments}
This work was supported by the National Natural Science Foundation of China (No. 62422210, No. 62672342), the Emerging Frontiers Cultivation Program of Tianjin University Interdisciplinary Center, the Hong Kong RGC theme-based Strategic Target Grant program (RGC grant STG1/M-501/23-N), the Hong Kong Global STEM Professor Scheme, and the Hong Kong Jockey Club  Charities Trust.

\bibliography{aaai2027}


\end{document}